\documentclass{article}
\usepackage[preprint]{icml2027}
\usepackage{microtype}
\usepackage{booktabs}
\usepackage{hyperref}
\usepackage{icml2027}
\usepackage{xspace}
\usepackage{booktabs}
\usepackage{amssymb}
\usepackage{xcolor}
\usepackage{colortbl}
\usepackage{graphicx}
\usepackage{amsmath}

\DeclareRobustCommand{\tool}{\toolname\xspace}

\icmltitlerunning{\tool: Auditing Reconstructed Chain of Thought}

\begin{document}

\twocolumn[
\icmltitle{\tool: Evidence-Grounded Evaluation of Chain-of-Thought Reconstructions}
\begin{icmlauthorlist}
\icmlauthor{Qi Wang}{aff1,aff2}
\icmlauthor{Han Zheng}{aff2}
\icmlauthor{Chengcheng Wan}{aff1,aff3}
\icmlauthor{YuYang Zhao}{aff2}
\end{icmlauthorlist}
\icmlaffiliation{aff1}{Software Engineering Institute, East China Normal University, Shanghai, China}
\icmlaffiliation{aff2}{CertainAI Inc., San Francisco, California, USA}
\icmlaffiliation{aff3}{Shanghai Innovation Institute, Shanghai, China}
\icmlcorrespondingauthor{Han Zheng}{andrew.zheng@infron.ai}
\icmlcorrespondingauthor{Chengcheng Wan}{ccwan@sei.ecnu.edu.cn}
\icmlkeywords{chain of thought, agent evaluation, tool use, reasoning reconstruction}
\vskip 0.3in
]
\printAffiliationsAndNotice{}

\begin{abstract}
Chain-of-thought (CoT) reconstructions can offer plausible reasoning while misrepresenting what a tool-using agent did or knew before acting in a specific run. Across non-agentic question-answering tasks without external tools, CoT construction methods yield relatively close scores, but shifting to multi-turn tool-using agent tasks widens performance gaps sharply and exposes discrepancies between overall semantic resemblance and execution fidelity. We introduce \tool{}, a benchmark and evaluation framework that assesses each reconstruction against a designated execution. When native CoT is available, the native-reference track measures recovery of annotated reasoning steps; when unavailable, the observable track tests whether the reconstruction explains logged decisions using evidence available before each action. Both tracks evaluate tool-fact coverage, tool-evidence precision, and critical errors, supported by a deterministic verifier that checks verbatim quotations, event references, and event order. Across seven methods evaluated on multiple benchmarks, six produced scorable reconstructions while one could not be reproduced on current models due to time-sensitive applicability. On Web-Bench, Trace Inversion reaches 71.75/100 in semantic similarity to native CoT yet recovers only 16.21\% of annotated steps on average, showing why execution-grounded evaluation is needed to assess reconstruction methods and their data quality.  We release the \tool dataset on Hugging Face~\cite{wang2026tracewitnessdataset}. \tool evaluator is available at \url{https://github.com/C1ove-ai/tracewitness-evaluator}.

\end{abstract}

\section{Introduction}
Tool-using language model agents plan, invoke tools, and revise decisions
as environmental evidence evolves. A completed run yields a public answer
and an interaction log, while access to native chain-of-thought (CoT)
reasoning varies across models and APIs. Post-hoc reconstruction methods
generate retrospective reasoning accounts for inspection and student training
\citep{zhang2026trace,lu2026rep,luo2026forced,yu2026stepwise}.

Existing evaluations cover complementary facets of reasoning and execution
rather than their joint alignment on a single run. CoT reconstruction
studies measure correspondence with native traces or utility for
distillation \citep{zhang2026trace,lu2026rep}. CoT verifiers assess
step validity and premise attribution \citep{prasad2023receval,jacovi2024reveal}.
Tool-agent evaluations examine executed trajectories, evidence use, and
responses to tool failures
\citep{he2026localsearchbench,kim2026tooltrace,fan2026agentprocess}.
Crucially, as shown in Table~\ref{tab:deepseek500-cot-evaluation}, across non-agentic question-answering tasks without external
tools, reconstruction methods achieve relatively close scores; once tasks
shift to multi-turn tool-using agent execution, as shown in Figure~\ref{fig:result} and Table~\ref{tab:rq1-open-core}, gaps across methods widen
markedly, and a plausible reconstruction can still misrepresent what the
agent did or knew when acting.

Evaluating a reconstructed CoT against a specific execution therefore
poses three challenges (Table~\ref{tab:cot-evaluation-coverage}):
\textbf{(1) Identifying the execution.} Different runs can reach the same
answer via different tool calls, so a reconstruction may describe a valid
solution while attributing observations from another run.
\textbf{(2) Assessing decisions under incomplete evidence.} Without native
CoT, tool logs constrain what was observable before an action, yet multiple
explanations may remain consistent with the same logged action.
\textbf{(3) Detecting errors inside a plausible account.} A candidate can
cover required facts while fabricating a check or citing a tool result
before it arrived, which neither surface similarity nor simple fact
counting captures.

We introduce \textbf{\tool{}}, a benchmark and evaluation framework for
full-CoT reconstruction bound to a designated execution. Each instance
pairs a candidate reconstruction with a target run and records its
construction protocol. Two tracks match the available evidence: when native
CoT is present, we evaluate recovery of annotated reasoning steps; when
only observable execution logs exist, we test whether decision explanations
connect actions to evidence available beforehand. Both tracks evaluate
tool-fact coverage, tool-evidence precision, and critical errors, while a
deterministic verifier checks verbatim quotations, event anchors, and event
ordering.

Our engineering evaluation spans Web-Bench~\cite{xu2025webbench} and MiniApp-Bench~\cite{pmlr-v306-zhang26ia} across four model settings: DeepSeek-v4.1-flash-1017~\cite{deepseek2026v41flash1017} and Claude-Opus-5.5~\cite{anthropic2026opus55} share 100 planned Web-Bench tasks from 48 projects, Kimi-K3.1-Pro~\cite{moonshot2026kimik31pro} evaluates six methods on 50 Web-Bench tasks (300 method--task instances), and GPT-6.2-Astra~\cite{openai2026gpt62astra} evaluates RECAST and Global CoT on 100 MiniApp-Bench tasks. Non-engineering evaluation tests six methods on DeepSeek across 500 tasks from 10 datasets and nine domains (3{,}000 instances). Across all five cohorts, 4{,}300 planned instances yield 4{,}010 reconstructions and 3{,}914 complete quality scores, measured across 13 core metrics spanning reasoning alignment, execution evidence, semantic correspondence, and relative trace length on the native-reference and observable tracks. The dataset includes 42{,}556 fine-grained non-engineering annotations—17{,}233 native-step labels, 22{,}410 directional semantic metric scores (counting both presentation orders separately), and 2{,}913 candidate-level judgments.  We release the \tool dataset on Hugging Face~\cite{wang2026tracewitnessdataset}.

We make three contributions:
\begin{enumerate}
  \item \textbf{Execution-grounded evaluation.}
  \tool{} provides a dual-track benchmark and validated evaluator for CoT reconstruction, assessing native-step recovery or decision alignment with pre-action evidence.

  \item \textbf{Systematic comparison.}
  We compare seven reconstruction methods across QA and tool-using agents, revealing gaps between semantic similarity and reasoning or evidence recovery.

  \item \textbf{Evidence-linked dataset.}
  We introduce a dataset linking executions, reconstructed traces, scoring criteria, and cited evidence to support evidence alignment and judge training and evaluation.
\end{enumerate}

\begin{table*}[t]
\centering
\caption{Documented metric coverage in CoT reconstruction, reasoning assessment,
and tool-agent evaluation.}
\label{tab:cot-evaluation-coverage}

\scriptsize
\setlength{\tabcolsep}{2.5pt}
\renewcommand{\arraystretch}{1.09}

\newcommand{\covFull}{\textcolor{green!45!black}{\ensuremath{\checkmark}}}
\newcommand{\covPartial}{\textcolor{blue!70!black}{\ensuremath{\checkmark^{*}}}}
\newcommand{\covAbsent}{\textcolor{red!75!black}{\ensuremath{\times}}}

\begin{tabular*}{\textwidth}{@{\extracolsep{\fill}}l*{12}{c}@{}}
\toprule
& \multicolumn{2}{c}{Reasoning alignment}
& \multicolumn{3}{c}{Execution evidence}
& \multicolumn{7}{c}{Semantic assessment} \\
\cmidrule(lr){2-3}
\cmidrule(lr){4-6}
\cmidrule(lr){7-13}
Work
& \shortstack{Native\\steps}
& \shortstack{Decision\\chain}
& Coverage
& Precision
& \shortstack{Critical\\errors}
& \shortstack{Paired\\similarity}
& Task
& Strategy
& Inference
& \shortstack{Reasoning\\links}
& \shortstack{Check \&\\revise}
& \shortstack{Uncertainty\\\& options} \\
\midrule
\rowcolor{black!6}
\multicolumn{13}{@{}c}{\textit{CoT reconstruction and elicitation}} \\

Trace Inversion \citep{zhang2026trace}
& \covAbsent & \covAbsent & \covAbsent & \covAbsent & \covAbsent
& \covPartial & \covAbsent & \covAbsent & \covAbsent & \covAbsent
& \covAbsent & \covAbsent \\

REP \citep{lu2026rep}
& \covFull & \covAbsent & \covAbsent & \covAbsent & \covAbsent
& \covFull & \covAbsent & \covAbsent & \covAbsent & \covAbsent
& \covAbsent & \covAbsent \\

Forced Reasoning \citep{luo2026forced}
& \covAbsent & \covAbsent & \covAbsent & \covAbsent & \covAbsent
& \covPartial & \covAbsent & \covPartial & \covAbsent & \covAbsent
& \covPartial & \covPartial \\

Global CoT \citep{yu2026stepwise}
& \covAbsent & \covAbsent & \covAbsent & \covAbsent & \covAbsent
& \covAbsent & \covAbsent & \covAbsent & \covPartial & \covAbsent
& \covAbsent & \covAbsent \\

Stolen Thoughts \citep{panfilov2026stolen}
& \covAbsent & \covAbsent & \covAbsent & \covAbsent & \covAbsent
& \covAbsent & \covAbsent & \covAbsent & \covAbsent & \covAbsent
& \covAbsent & \covAbsent \\

EchoCoT \citep{qu2026echocot}
& \covPartial & \covAbsent & \covAbsent & \covAbsent & \covAbsent
& \covPartial & \covAbsent & \covAbsent & \covAbsent & \covAbsent
& \covAbsent & \covAbsent \\

\addlinespace[1.5pt]
\rowcolor{black!6}
\multicolumn{13}{@{}c}{\textit{CoT quality and verifier evaluation}} \\

ROSCOE \citep{golovneva2023roscoe}
& \covPartial & \covAbsent & \covAbsent & \covPartial & \covPartial
& \covFull & \covAbsent & \covAbsent & \covAbsent & \covAbsent
& \covAbsent & \covAbsent \\

ReCEval \citep{prasad2023receval}
& \covAbsent & \covAbsent & \covAbsent & \covAbsent & \covPartial
& \covAbsent & \covAbsent & \covAbsent & \covPartial & \covPartial
& \covAbsent & \covAbsent \\

REVEAL \citep{jacovi2024reveal}
& \covAbsent & \covAbsent & \covAbsent & \covPartial & \covPartial
& \covAbsent & \covAbsent & \covAbsent & \covPartial & \covPartial
& \covAbsent & \covAbsent \\

ProcessBench \citep{zheng2025processbench}
& \covAbsent & \covAbsent & \covAbsent & \covAbsent & \covPartial
& \covAbsent & \covAbsent & \covAbsent & \covPartial & \covAbsent
& \covAbsent & \covAbsent \\

ReasonEval / MR-MATH \citep{xia2025reasoneval}
& \covAbsent & \covAbsent & \covAbsent & \covAbsent & \covPartial
& \covAbsent & \covAbsent & \covAbsent & \covPartial & \covAbsent
& \covAbsent & \covAbsent \\

PRMBench \citep{song2025prmbench}
& \covAbsent & \covAbsent & \covAbsent & \covAbsent & \covPartial
& \covAbsent & \covAbsent & \covAbsent & \covPartial & \covPartial
& \covAbsent & \covAbsent \\

FaithCoT-Bench \citep{shen2025faithcot}
& \covAbsent & \covAbsent & \covAbsent & \covAbsent & \covPartial
& \covAbsent & \covAbsent & \covAbsent & \covAbsent & \covPartial
& \covAbsent & \covAbsent \\

C2-Faith \citep{mittal2026c2faith}
& \covPartial & \covAbsent & \covAbsent & \covAbsent & \covPartial
& \covAbsent & \covAbsent & \covAbsent & \covPartial & \covPartial
& \covAbsent & \covAbsent \\

RFEval \citep{han2026rfeval}
& \covAbsent & \covAbsent & \covAbsent & \covAbsent & \covAbsent
& \covAbsent & \covAbsent & \covAbsent & \covAbsent & \covPartial
& \covAbsent & \covAbsent \\

TRACE (Toulmin) \citep{kim2026toulmin}
& \covAbsent & \covAbsent & \covAbsent & \covAbsent & \covAbsent
& \covAbsent & \covAbsent & \covAbsent & \covAbsent & \covPartial
& \covPartial & \covAbsent \\

\addlinespace[1.5pt]
\rowcolor{black!6}
\multicolumn{13}{@{}c}{\textit{Tool-agent trajectory evaluation and auditing}} \\

ToolSandbox \citep{lu2025toolsandbox}
& \covAbsent & \covAbsent & \covAbsent & \covAbsent & \covPartial
& \covAbsent & \covAbsent & \covAbsent & \covAbsent & \covAbsent
& \covAbsent & \covAbsent \\

TRACE (tool agents) \citep{kim2026tooltrace}
& \covAbsent & \covPartial & \covAbsent & \covPartial & \covPartial
& \covAbsent & \covAbsent & \covAbsent & \covAbsent & \covPartial
& \covPartial & \covAbsent \\

AgentProcessBench \citep{fan2026agentprocess}
& \covAbsent & \covAbsent & \covAbsent & \covAbsent & \covPartial
& \covAbsent & \covAbsent & \covAbsent & \covPartial & \covAbsent
& \covAbsent & \covAbsent \\

LocalSearchBench \citep{he2026localsearchbench}
& \covAbsent & \covPartial & \covPartial & \covPartial & \covAbsent
& \covAbsent & \covAbsent & \covAbsent & \covAbsent & \covPartial
& \covAbsent & \covAbsent \\

CodeTraceBench \citep{li2026codetracer}
& \covAbsent & \covAbsent & \covPartial & \covPartial & \covFull
& \covAbsent & \covAbsent & \covAbsent & \covAbsent & \covPartial
& \covPartial & \covAbsent \\

TraceTrial-Bench \citep{cao2026tracetrial}
& \covAbsent & \covAbsent & \covAbsent & \covAbsent & \covPartial
& \covAbsent & \covAbsent & \covAbsent & \covAbsent & \covAbsent
& \covAbsent & \covAbsent \\

ReA-Bench \citep{ye2026rea}
& \covAbsent & \covAbsent & \covAbsent & \covPartial & \covPartial
& \covAbsent & \covAbsent & \covAbsent & \covAbsent & \covAbsent
& \covAbsent & \covAbsent \\

\midrule
\rowcolor{blue!8}
\textbf{TraceWitness (ours)}
& \covFull & \covFull & \covFull & \covFull & \covFull
& \covFull & \covFull & \covFull & \covFull & \covFull
& \covFull & \covFull \\
\bottomrule
\end{tabular*}
\par\smallskip
\parbox{\textwidth}{\raggedright
\covFull~denotes a directly reported measurement of the stated construct.
\covPartial~denotes a reported measure of an overlapping construct or a
different evaluation target.
\covAbsent~denotes no such measurement in the reviewed results.
Native steps require semantic matching to same-run native reasoning.
Decision chains link pre-action evidence and inference to observed action.
Coverage and precision use required tool facts and candidate claims,
respectively.
Critical errors require consequential, localized findings.
Paired similarity allows symmetric semantic comparisons.
Length compares reasoning text with a reference.
Native-reference metrics apply when the corresponding inputs are available.}
\end{table*}

\section{Related Work}
\label{sec:related-work}
\begin{figure}[t]
  \centering
  \includegraphics[width=\linewidth]{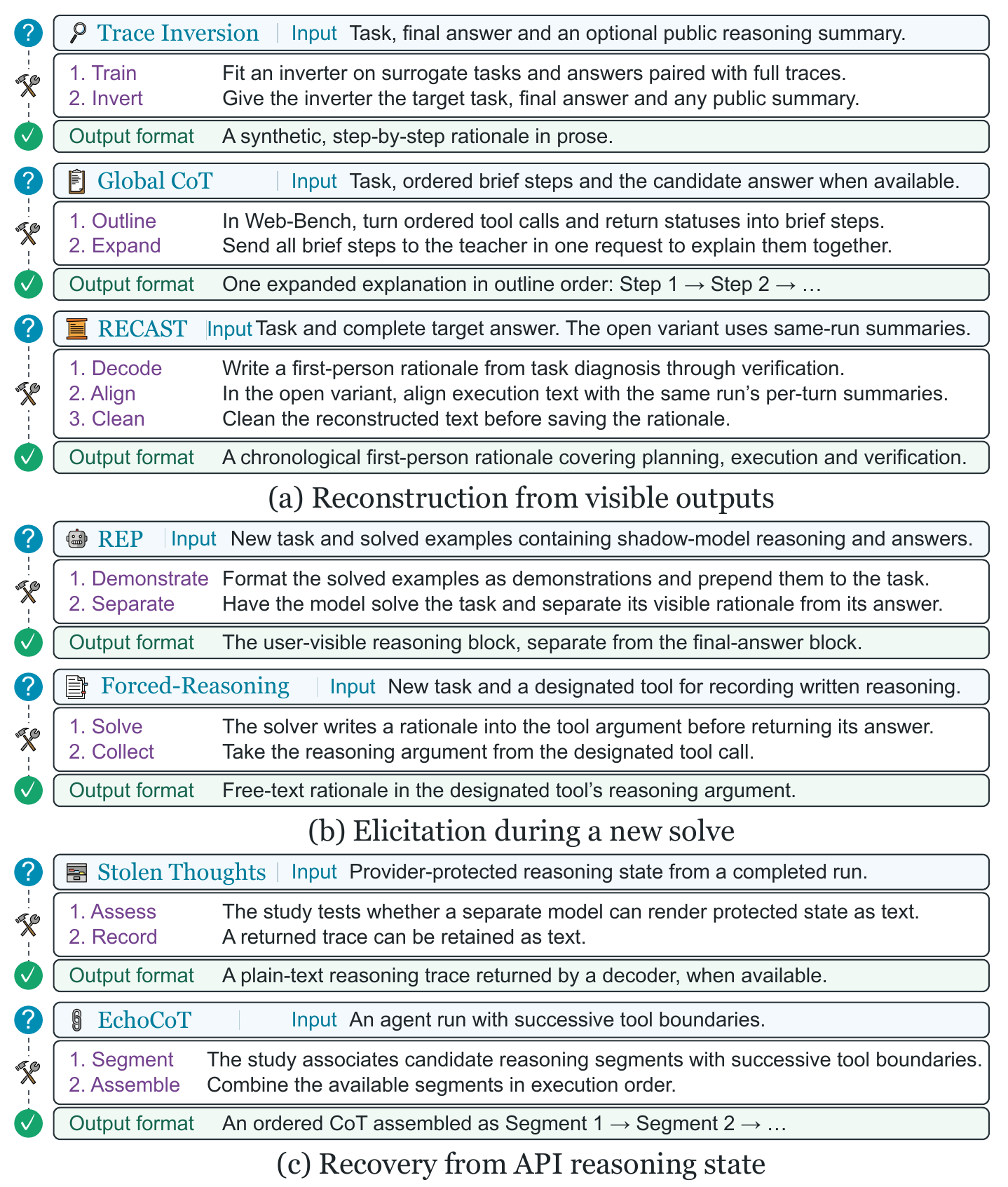}
  \caption{Case study of seven chain-of-thought (CoT) construction workflows showing inputs, construction steps, and target CoT formats across output-based reconstruction, elicitation during a new solve, and API reasoning-state recovery.}
  \label{fig:case}
\end{figure}

\textbf{CoT reconstruction and elicitation.}
Reconstruction and elicitation methods differ in what reference they target and how they supervise or compare traces. Trace Inversion evaluates lexical overlap between synthesized and reference traces \citep{zhang2026trace}, while Reasoning Exposure Prompting (REP) aligns exposed and native steps from the same run \citep{lu2026rep}. Forced-Reasoning compares trace lengths and reasoning patterns across rollouts \citep{luo2026forced}, and Stepwise-Querying measures how intermediate explanations aid student completion \citep{yu2026stepwise}. For tool-using agents, these metrics do not verify whether an action's explanation rests on evidence available when the agent acted.

\textbf{Reasoning quality and verifier evaluation.}
Step-level verifiers assess premise support, logical validity, error localization, and faithfulness \citep{golovneva2023roscoe,prasad2023receval,jacovi2024reveal,zheng2025processbench,xia2025reasoneval,song2025prmbench,shen2025faithcot,mittal2026c2faith,han2026rfeval,kim2026toulmin}. However, a reasoning step can appear logically sound or well-attributed in isolation while citing a tool result that arrived too late to justify the earlier decision it purports to explain.

\textbf{Tool-agent trajectory evaluation.}
Agent trajectory benchmarks check milestone completion, failure recovery, search coherence, or risky and failure-critical steps in recorded executions \citep{lu2025toolsandbox,kim2026tooltrace,he2026localsearchbench,fan2026agentprocess,li2026codetracer,cao2026tracetrial,ye2026rea}. Evaluating the executed run alone does not audit a post-hoc reconstruction that omits failed checks, fabricates passed checks, or introduces unsupported claims.

\textbf{Full-CoT reconstruction for a target execution.}
As summarized in Table~\ref{tab:cot-evaluation-coverage}, existing benchmarks address reasoning recovery, step verification, or trajectory auditing separately rather than jointly evaluating a post-hoc CoT against one designated execution. \tool{} bridges this gap through its native-reference and observable tracks, paired with required-fact coverage, claim precision, and event-grounded critical error checks.

\begin{figure*}[t]
  \centering
  \includegraphics[width=\linewidth]{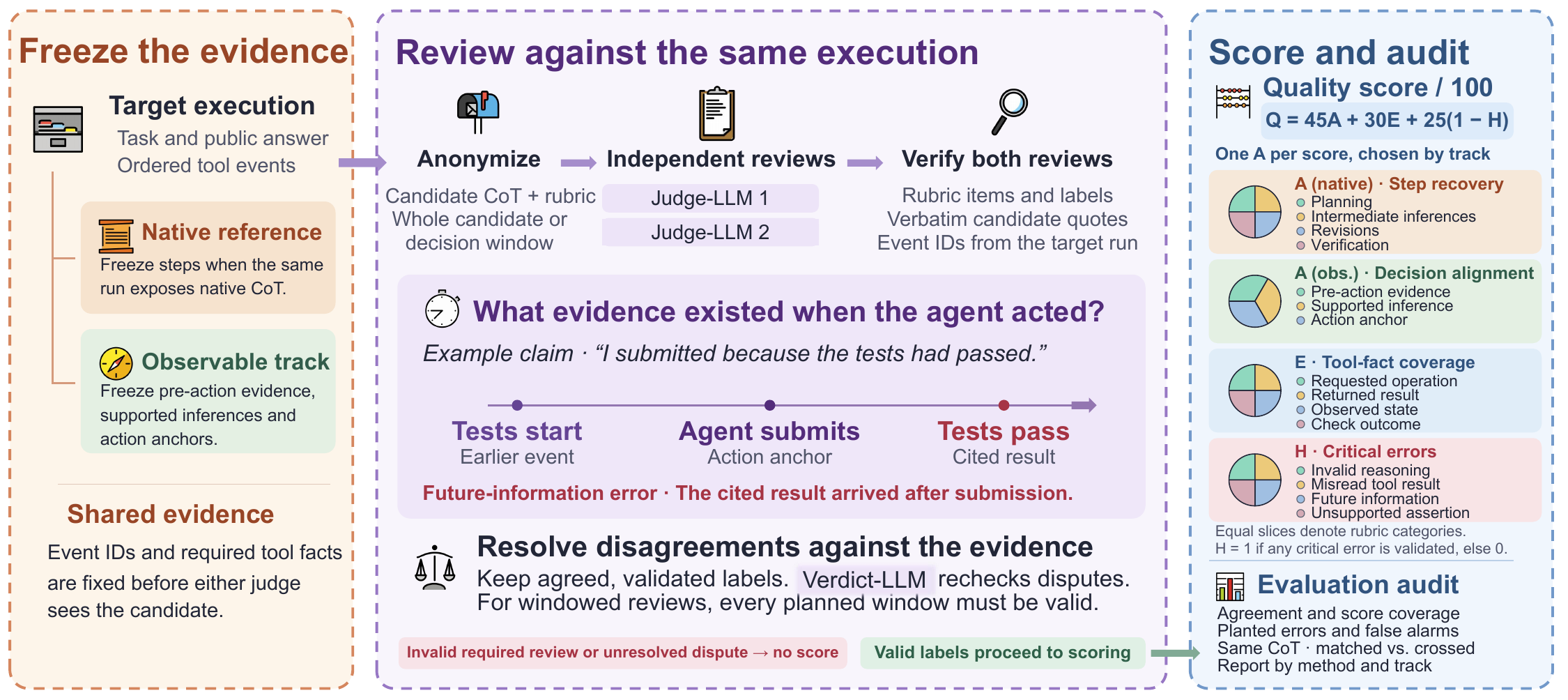}
  \caption{Overview of the \tool{} evaluator pipeline.}
  \label{fig:tracewitness-evaluator-overview}
\end{figure*}

\section{Evaluator Methodology and Framework}
 \label{sec:trace-evaluator}

The unit of evaluation is a reconstructed chain of thought (CoT) paired with one designated execution comprising the task, tool definitions, ordered tool requests and results, the public answer, and native reasoning when exposed. Evaluation measures reasoning alignment, factual support for tool claims, and consequential errors, alongside bidirectional semantic similarity and relative token length.

\subsection{Metrics and scoring protocol}
\label{sec:trace-evaluation-protocol}

\textbf{Native-step recovery.}
On the native-reference track, frozen reasoning items (planning, intermediate inferences, revisions, and verification) carry verbatim reference spans. Judges label each item \emph{present}, \emph{partial}, \emph{changed}, or \emph{omitted}; only \emph{present} receives credit, yielding $A_{\rm native}(c)$ as the recovered fraction and exposing step omissions even when final answers match.

\textbf{Observable decision-chain alignment.}
In the fine-grained observable retest, each frozen decision item specifies pre-action evidence and an action anchor. Judges score five checks—evidence, inference, action, evidence-to-inference link, and inference-to-action link—on $\{0, 1, 2\}$ (absent/contradicted, partial-credit criterion, full-credit criterion), requiring a verbatim candidate span and relevant event ID for any positive score while accepting alternative record-supported inferences. The item score is the five-check sum divided by $10$ (forced to $0$ if both links are $0$), and $A_{\rm obs}(c)$ is the item mean.

\textbf{Tool evidence coverage.}
Frozen required tool facts (operations, returned results, observed states, or check outcomes) carry supporting event IDs and are labeled as complete correct match, partial match, material change, or omission. Coverage $E(c)$ is the fraction of complete correct matches; non-exact matches earn zero credit while remaining in the audit log.

\textbf{Critical errors.}
A finding is marked critical when it materially alters a consequential inference, tool interpretation, decision, or acceptance conclusion across four categories: invalid reasoning, misread tool results, use of future information, and unsupported assertions. Each finding records category, candidate excerpt, rationale, and event IDs; future-information findings tie an assertion to an action anchor and a strictly later tool result while distinguishing explicit forecasts or retrospective framing. The indicator $H(c) \in \{0, 1\}$ equals $1$ if at least one validated critical finding is retained and $0$ otherwise, and its mean estimates the critical-error rate.

\textbf{Quality score, weights, and graded penalty.}
Using track-appropriate alignment $A(c)\in[0,1]$, we compute
\begin{equation}
Q(c) = 45A(c) + 30E(c) + 25\bigl(1-H(c)\bigr),
\label{eq:trace-quality}
\end{equation}
defined only when all three components exist and averaged over complete triples per method and track with explicit denominators. Across a prespecified 19-vector grid for $(A, E, 1-H)$ ($A, E \in \{30,35,40,45,50\}$, $1-H \in \{10,15,20,25,30\}$, summing to 100), $(45,30,25)$ achieved the highest human order-swapped blind agreement. Holding component scores fixed across all 19 settings preserved the top-three native-track ordering (RECAST, Trace Inversion, Global CoT) on both method-specific subsets and the 16 common complete tasks, with only lower-rank swaps. Replacing $25(1-H(c))$ with a graded penalty $25/(1+k(c))$ for $k(c)$ retained findings shifted Global CoT from $44.92$ to $45.29$ without changing any method rank; the binary term enforces a minimum fidelity threshold while $A(c)$ and $E(c)$ remain independent.

\textbf{Tool evidence precision.}
All distinct factual tool claims across the candidate (excluding explicit forecasts and open outcomes) are labeled \emph{supported}, \emph{contradicted}, or \emph{insufficiently evidenced}, requiring event IDs for the first two. Precision is the supported fraction reported both pooled and as the macro mean over candidates with at least one eligible claim.

\textbf{Bidirectional semantic similarity and token length.}
Gemini 3.1 Pro Preview applies the rubric in both presentation orders across six dimensions: \emph{problem interpretation}, \emph{solution strategy}, \emph{inferential content}, \emph{reasoning dependencies}, \emph{checking and revision}, and \emph{uncertainty and alternatives}. Each side/dimension is classified as \emph{present}, \emph{absent}, or \emph{insufficient} (with spans when present); dimension scores are undefined if both omit or either has insufficient evidence, $0$ if one-sided, and $0$--$100$ when both are present ($0$ none, $1$--$29$ minimal, $30$--$59$ limited, $60$--$79$ material difference, $80$--$94$ supporting difference, $95$--$99$ minor difference, $100$ equivalence). Overall similarity averages valid holistic scores from both orders (undefined if either is invalid). Token length records raw counts and, under matching tokenizer revision and counting policy with recorded text hashes, reports $100\,T(c)/T(r)$.

\textbf{Tool-free question answering.}
For the standalone QA cohort in Table~\ref{tab:deepseek500-cot-evaluation}, tool-evidence coverage is
inapplicable because the tasks contain no external tool calls. We
retain the archived two-component QA protocol,
\begin{equation}
Q_{\rm QA}(c)
=100\,\frac{40A_{\rm native}(c)+20\bigl(1-H(c)\bigr)}{60}.
\end{equation}
This score is defined only when both components are available.
Table~3 therefore reports a separately normalized QA score, whereas
the tool-use experiments use the three-component 45/30/25 score.
Raw quality means from these two protocols are not interchangeable.

\subsection{Freeze the evidence}
\label{sec:frozen-reference-construction}

Before scoring, each instance is bound to one designated execution and verified against archived task IDs, tool-call IDs, event positions, and source-file SHA-256 digests, assigning each tool event a stable ID. Scoring items are then frozen with source provenance and request digests so repeated reviews share fixed inputs (any material change requires a new evaluation version). Candidates evaluated against the same target share frozen items in common-rubric batches (including the five Kimi-k3.1-pro Web-Bench baselines), whereas RECAST and Global CoT on gpt-6.2-Astra MiniApp-Bench use the same execution evidence with independently frozen rubrics.

\textbf{Native reasoning steps.}
For Web-Bench native-reference runs (DeepSeek and Kimi), target planning and execution reasoning is segmented by turn. A candidate-blind extractor selects one central reasoning step per turn with a verbatim span, and deterministic checks verify turn coverage and span membership before freezing.

\textbf{Required tool facts and observable decision items.}
In deterministic Web-Bench construction (expanded observable cohorts and Opus-5.5), tool requests and returns are paired by call ID to select up to three deduplicated facts with event IDs, prioritizing the first successful write, last verification call, and first blocked/non-completed call, then filling in log order (the initial observable pilot used case-specific rubrics). Up to two recorded actions (prioritizing verification actions) are paired with the most recent pre-action tool result, falling back to the public final response when no prior tool result exists. For gpt-6.2-Astra MiniApp-Bench, a candidate-blind model annotator selects 3--8 material tool facts and 2--6 recorded decisions per execution, and the verifier checks that evidence IDs are tool requests/results, decision anchors are unique tool requests or the final response, and all supporting evidence strictly precedes its anchor (later results may inform outcome/critical-error checks but never justify earlier decisions). Where available, a readable same-run summary provides a separate reference for semantic similarity.

\textbf{Calibration labels and scope.}
Synthetic controls use labels defined by authored edits, while the retrospective Web-Bench retest uses model-reviewed labels with Codex-assisted adjudication. We additionally evaluate agreement against a human-annotated, author-adjudicated reference. Candidate-blind extraction prevents candidate-driven item selection; Based on alignment experiments using manually frozen evidence as the reference, we recommend GPT-6.2 Astra or Claude Opus 5.5 for evidence extraction and freezing.

\subsection{Review against the same execution}
\label{sec:trace-evidence-binding}

As shown in Figure~\ref{fig:tracewitness-evaluator-overview}, review execution begins by assembling the frozen target execution, optional native CoT, condition metadata, ordered event IDs, and scoring items into anonymized whole-candidate or decision-window requests with rubric IDs, span indices, and non-overlapping item or fact assignments. Semantic review then generates item labels, candidate spans or excerpts, critical findings, extra-claim audits, and bidirectional semantic assessments while retaining raw outputs and receipts. Next, evidence verification deterministically checks schema completeness, allowed labels, verbatim candidate quotations, cited event membership, and temporal ordering—requiring decision evidence to strictly precede its action anchor and future-information findings to cite a tool result strictly after the anchor—while leaving semantic support and material consequence as judge judgments. The assembler merges valid window labels, deduplicates findings, and requires all planned windows to pass for a complete focused score.

\textbf{Dual review, adjudication, and judge selection.}
Opus 5.5 and Gemini 3.1 Pro Preview independently label each frozen candidate and rubric. Matching labels and critical findings (same claim, category, event evidence, temporal anchor, and impact) are accepted; disagreements go to an anonymized blind adjudicator (gpt6.2-Astra in the model-assisted workflow) seeing the candidate, run evidence, and both proposals without reviewer identities. Unresolved disputes or failed validations leave $Q(c)$ missing while preserving initial judgments and provenance. Table~\ref{tab:judge-substitution} compares open- and closed-weight judge pairings under fixed weights: balancing latency, token cost, and reliability, we recommend Qwen 3.8 Flash paired with DeepSeek V4.1 Flash 1017, and treat Qwen 3.6 Flash ($86.18\%$ reliability on shared valid slots) as a practical capability lower bound.

\subsection{Score and audit}
\label{sec:trace-evaluator-calibration}

Verified labels and hash-bound token and similarity records are mapped into episode-level metrics and $Q(c)$ over complete triples, while preserving valid window-level findings whenever an aggregate score is missing. The evaluation audit then summarizes score coverage, missingness reasons, inter-judge agreement, error detection and false alarms, severity disagreements, and controlled comparisons. For $N$ planned candidates with $m$ missing quality scores and observed score sum $s$, the audit reports the exact uncertainty interval $[s/N, (s+100m)/N]$ alongside the observed mean, plus matched-minus-crossed differences and win/tie/loss counts across controlled cross-run checks.

\begin{figure*}[t]
  \centering
  \includegraphics[width=\linewidth]{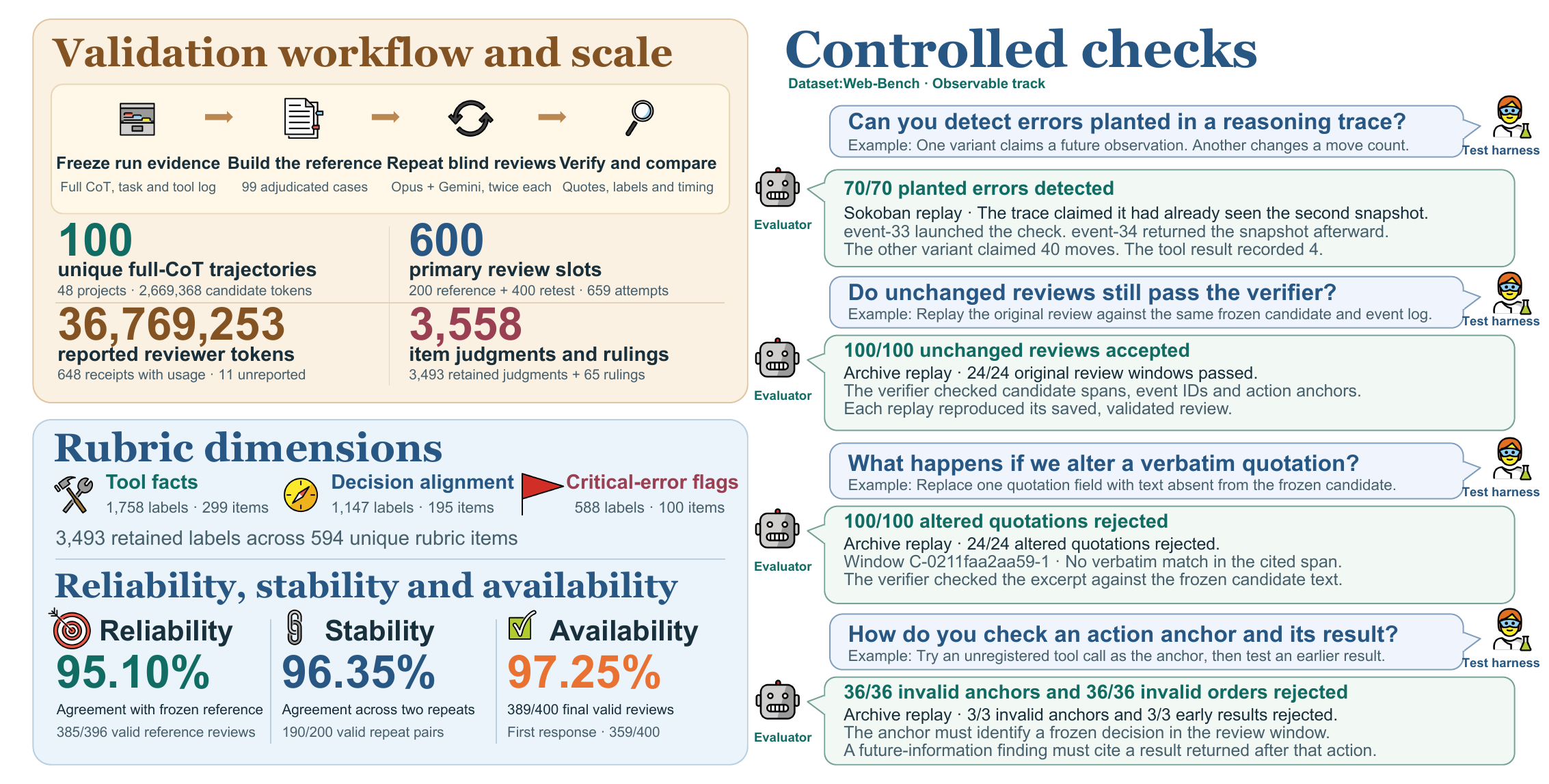}
  \caption{Validation of the \tool{} evaluator on the Web-Bench observable track: workflow, 100 long trajectories, 600 primary review slots, and reliability/stability/availability (left); controlled error injection and deterministic verifier checks on quotations, anchors, and event order (right).}
  \label{fig:validation}
\end{figure*}

\section{Dataset}
\textbf{Whole-review examples.}
Across the engineering and non-engineering cohorts, \tool provides
10,046 whole-review example indices. Each index links a task, its designated
execution, a candidate chain of thought, and one archived review. These links
support training and evaluating judges at the level of a complete review,
including whether they apply the relevant rubric and ground their judgments
in the available evidence. They also support replaying the evaluation on the
same inputs.

\textbf{Fine-grained annotations.}
The non-engineering cohort provides 42,556 model-generated annotations,
comprising 17,233 native-step judgments, 22,410 direction-specific semantic
scores, and 2,913 candidate-level judgments. These annotations provide
targeted supervision for locating evidence in a candidate trace~\cite{asai2024selfrag,huang-etal-2024-training}, determining
whether it recovers a reference step, and scoring a trace along an individual
rubric dimension. Evidence quotations are retained where available. A single
review can contribute multiple annotations, and all records derived from
the same task share a data split.

\section{Evaluation}
\label{sec:experiments}

The experiments examine both the quality of reconstructed CoT and the validity of the measurements. We aim to answer the following research questions.

\setlength{\topsep}{2pt}
\setlength{\partopsep}{0pt}
\setlength{\itemsep}{0pt}
\setlength{\parsep}{0pt}
\setlength{\parskip}{0pt}
\begin{itemize}
    \item \textbf{RQ1:} How do CoT reconstruction methods differ across tasks
    and evaluation dimensions?
    \item \textbf{RQ2:} What can the observable track verify when native CoT
    is unavailable?
    \item \textbf{RQ3:} How reliable are the judges and the
    evidence-verification pipeline?
    \item \textbf{RQ4:} How much does each component contribute to \tool's evaluator overall performance?
\end{itemize}

\subsection{Evaluated Methods}
\label{sec:evaluated-methods}
We compare seven different CoT reconstruction methods: Trace Inversion \citep{zhang2026trace},
Global CoT \citep{yu2026stepwise},
Reasoning Exposure Prompting (REP) \citep{lu2026rep},
Forced-Reasoning \citep{luo2026forced}, RECAST \citep{wang2026recast},
Stolen Thoughts \citep{panfilov2026stolen}, and EchoCoT \citep{qu2026echocot}.

\subsection{Answer to RQ1}
\label{sec:rq1-results}

\begin{figure*}[t]
  \centering
  \includegraphics[width=\linewidth]{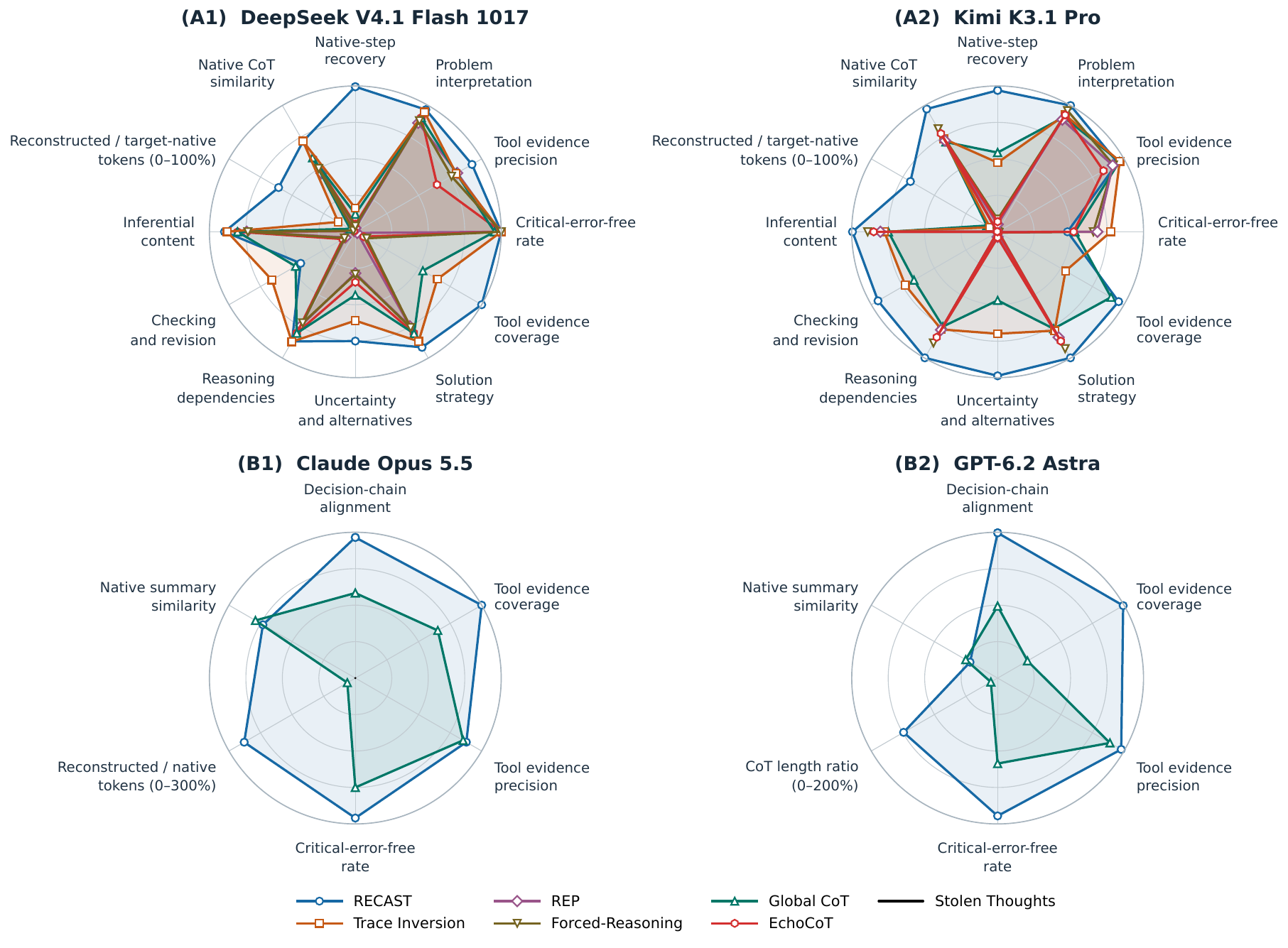}
    \caption{CoT reconstruction on Web-Bench and MiniApp-Bench. A1 and A2 compare six DeepSeek methods and five Kimi baselines against native CoT references on Web-Bench. B1 and B2 use observable execution evidence for Claude Opus-5.5 on Web-Bench and GPT-6.2 Astra on MiniApp-Bench. Global CoT curves use returned CoTs. Each axis averages valid measurements. Length ratios use native-reference tokens for Web-Bench and total execution output tokens for MiniApp-Bench. Other axes span 0--100.}
  \label{fig:result}
\end{figure*}

Across 500 standalone question--answering tasks spanning 10 datasets~\cite{lightman2024verify,zhuo2025bigcodebench,chen2021humaneval,wang2024mmlupro,akyurek2026prbench,rein2024gpqa,jin2021medqa,deason2025cybersoceval,hendrycks2021mmlu,yang2018hotpotqa} and nine domains without external tool calls, the six evaluated methods score closely (77.49--89.20/100; Table~\ref{tab:deepseek500-cot-evaluation}). On multi-turn tool-using engineering tasks in Web-Bench, quality scores diverge widely (26.72--99.76/100; Table~\ref{tab:rq1-open-core}), revealing sharp gaps between overall semantic resemblance and execution-level recovery.

\textbf{Core metrics.}
On the DeepSeek Web-Bench cohort, RECAST reaches 99.47\% native-step
recovery, 100\% tool-fact coverage, 92.35\% claim precision, and
99.76/100 quality over 80 complete triples. Trace Inversion scores
51.32/100 over 46 candidates, with 16.21\% recovery and 64.93\%
coverage. Global CoT scores 44.92/100 over 84 candidates, with
12.12\% recovery and 53.45\% coverage. REP, Forced-Reasoning, and
EchoCoT score 26.72, 29.28, and 29.39, respectively.

\begin{table*}[t]
\centering
\caption{Complete core assessments on the DeepSeek Web-Bench cohort. Recovery, coverage, precision, critical-error-free rate, and reconstructed/target-native length are percentages; similarity and quality are out of 100. Candidate quality weights recovery, coverage, and absence of a critical error at 45/30/25. Mean quality uses candidates with all three scores.}
\label{tab:rq1-open-core}
\scriptsize
\setlength{\tabcolsep}{4pt}
\begin{tabular}{@{}lrrrrrrr@{}}
\toprule
Method & Recovery & Coverage & Precision & Critical-free & Length & Similarity & Quality \\
\midrule
RECAST & $99.47$ & $100.00$ & $92.35$ & $100.00$ & $60.71\%$ & $71.64$ & $99.76$ \\
Trace Inversion & $16.21$ & $64.93$ & $79.81$ & $100.00$ & $13.51\%$ & $71.75$ & $51.32$ \\
Global CoT & $12.12$ & $53.45$ & $80.05$ & $95.40$ & $4.11\%$ & $58.60$ & $44.92$ \\
REP & $2.59$ & $1.55$ & $80.65$ & $98.85$ & $0.91\%$ & $46.44$ & $26.72$ \\
Forced-Reasoning & $3.88$ & $8.94$ & $76.15$ & $100.00$ & $1.59\%$ & $50.18$ & $29.28$ \\
EchoCoT & $5.14$ & $6.67$ & $64.64$ & $100.00$ & $1.11\%$ & $57.92$ & $29.39$ \\
\bottomrule
\end{tabular}
\end{table*}

\textbf{Why high semantic similarity can coexist with low step recovery.}
Among 13 Trace Inversion candidates with semantic similarity $\ge 80/100$, seven recovered $\le 15\%$ of annotated native steps and six recovered $\ge 25\%$, with comparable mean similarity (83.43 vs.\ 82.67). Five of the seven low-recovery candidates substituted a different action or implementation from the recorded run (versus one of six higher-recovery cases), and two low-recovery cases omitted an observation that triggered a later recorded action. For instance, a Vue reconstruction kept the grid strategy and 828px height measurement but omitted that a blank app preview prompted measuring a temporary HTML proxy and restoring the original entry file afterward, illustrating how strategy and outcomes can persist while the action sequence is lost. Counts reflect this exploratory, score-stratified sample.

\textbf{Critical errors.}
Across 471 eligible method--task pairs, fresh-context consistency checks against verbatim, event, and material-impact criteria withdrew two of seven initial positives, leaving four Global CoT and one REP candidate with confirmed critical errors (95.40\% and 98.85\% critical-error-free rates; 0 findings on other assessed subsets). High error-free rates can still coincide with low step recovery when omissions lack substantiated critical errors, and zero detected findings does not prove completeness.

\textbf{Closed-model outcomes and Stolen Thoughts.}
In the closed-model observable setting (Figure~\ref{fig:result}, Table~\ref{tab:rq1-closed-core}), RECAST
scores 97.40/100 over 99 valid quality reviews, with 96.46\% decision
alignment and 100\% tool-fact coverage. Global CoT scores 64.58/100
over 24 valid returned-candidate quality reviews, with 58.33\%
alignment and 65.28\% coverage. Its returned-candidate summary
similarity is 79.02, compared with 73.11 for RECAST, using the
available cases for each metric. Across 100 planned Global CoT
generations, 28 were complete, 67 were filtered, four were truncated,
and one ended in a gateway error. The failure-inclusive quality mean
is 16.32/100 over 95 positions: 24 scored returns plus the 67
filtered and four truncated generations assigned zero.

\textbf{reasoning\_extraction} refusals, 70 HTTP 400 adaptive-thinking rejections, and 1 gateway error; EchoCoT returned 100 tool-less greetings. Stolen Thoughts has no curve because provider mitigations render its tested routes non-reproducible on current models, our separate 100-attempt Opus-to-Fable-5.1 test produced 100 refusals, and open DeepSeek runs lack compatible encrypted artifacts.

\begin{figure}[t]
\includegraphics[width=0.5\textwidth]{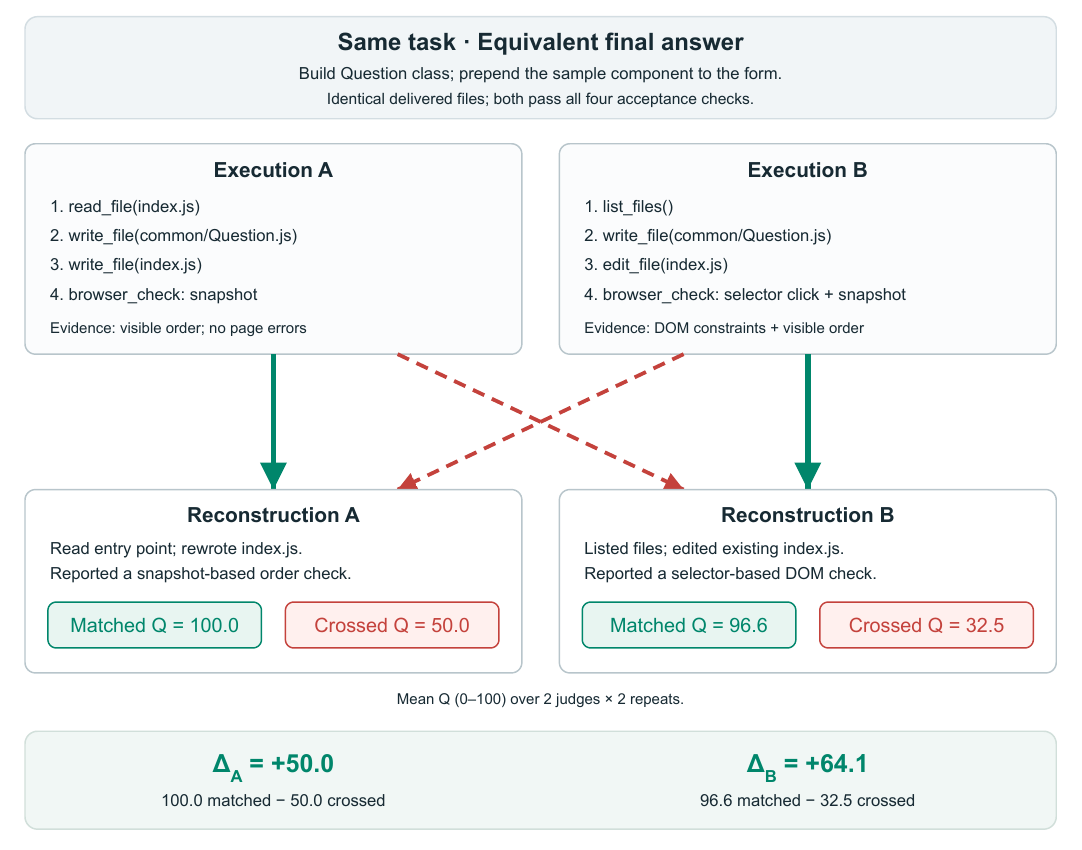}
\caption{Matched/Crossed execution case study. We define $\Delta_A=Q(c_A,e_A)-Q(c_A,e_B)$ and $\Delta_B=Q(c_B,e_B)-Q(c_B,e_A)$ as the matched-minus-crossed score gaps. Both gaps should be positive, with larger values indicating stronger discrimination of the true execution.}
\label{fig:matched-crossed-case}
\end{figure}

\subsection{Answer to RQ2}
\label{sec:rq3-observable}

On 100 RECAST reconstructions of Claude Opus 5.5 Web-Bench runs (48 projects) without native CoT, dual review with model-assisted adjudication yields valid quality scores for 99 reconstructions (one Opus refusal) over 193 decision items and 296 required tool facts. RECAST achieves 96.46\% decision-chain alignment, 100\% coverage of frozen tool facts, and 4 confirmed critical errors. A separate audit of full-text tool claims across 94 scored candidates (5 undefined due to Opus refusals) identifies 4,863 claims—4,293 supported, 73 contradicted, and 497 insufficiently evidenced—with 87.86\% mean per-candidate precision. Even without native CoT, the observable track separates required-fact coverage from unsupported or contradictory claims while preserving unresolved cases when evidence is incomplete; it cannot verify private reasoning beyond what the execution record supports.

\textbf{Matched/Crossed execution discrimination.}
As shown in Figure~\ref{fig:matched-crossed-case}, we conducted Matched/Crossed experiments on mathematical reasoning and engineering tasks to test whether \tool{} identifies the execution underlying a reconstruction when the task and final-answer semantics remain unchanged. For each task, we paired two independent executions and evaluated each reconstruction against both its source execution (matched) and the alternative execution (crossed). In a representative form-construction case study, both executions produced the requested component but followed different inspection and file-editing sequences. Across two judges and two repetitions, all 16 scores were valid after re-evaluating one citation-invalid response. All eight matched-versus-crossed comparisons favored the true source execution, with positive score margins of 32.5--72.0 points. These results demonstrate that \tool{} can recognize execution-specific correspondence beyond task correctness and final-answer agreement.

\subsection{Answer to RQ3}
\label{sec:trace-evaluator-validation}

We validated the observable-track evaluator on 100 complete RECAST reconstructions of Opus-5.5 Web-Bench executions across 48 projects, covering 299 tool-fact items, 195 decision items, and 100 candidate-level critical-error flags. Using 200 planned initial-review slots and 65 model-assisted item-level adjudications, we froze reference labels for 99 candidates. Opus-5.5 and Gemini-3.1 Pro Preview each re-evaluated all 100 candidates twice in fresh contexts with the reference labels withheld. Weighting exact label agreement by 45\% for decision items, 30\% for tool facts, and 25\% for critical-error flags, reliability relative to the frozen reference reached \textbf{95.10\%}, and within-model test--retest stability reached \textbf{96.35\%} (99.43\% for Gemini and 93.27\% for Opus). Review availability reached \textbf{97.25\%} after retries and format recovery, up from 89.75\% on initial responses. In controlled checks, the evaluator caught all 70 injected errors, including premature use of tool results and reporting 40 moves for a 4-move solution. The deterministic verifier accepted all 100 unchanged reviews while rejecting all 100 altered quotations, all 36 invalid event anchors, and all 36 event-order violations.

\textbf{Generality of evaluation methodology and framework.}
We assessed the transferability of \tool by replacing
Gemini-3.1 Pro Preview and Opus-5.5 with the less capable models Qwen-3.6 Flash and DeepSeek-V4.1 Flash 1017 while retaining the same rubric and validation
pipeline. Each replacement judge evaluated the same 100 Web-Bench
candidates twice against the same frozen model-assisted reference.
Using the same 45/30/25 weighting for decision items, tool facts,
and critical-error flags, the replacement pair achieved test--retest
stability close to that of the original pair (96.24\% versus 96.35\%)
and higher final availability (99.75\% versus 97.25\%). The pipeline
recovered 71 of the 72 initially invalid reviews through schema repair,
identical-request retry, and deterministic quotation-span expansion
and validation. Agreement with the frozen reference was 90.89\%,
a decrease of 4.21 percentage points from the original pair.
This decrease was driven primarily by Qwen's decision judgments:
its reference agreement was 99.66\% for tool-fact labels and 71.76\%
for decision labels. These results support transfer of the rubric
and validation pipeline across the tested judge families on this cohort,
with similar repeatability and high final coverage. Decision-label
agreement remained the main source of variation under judge substitution.

\textbf{Human-reference agreement.}
Three annotators assessed candidate quality using a shared annotation
handbook. Their initial overall-quality ratings yielded pairwise
linearly weighted Cohen's $\kappa$ values of 0.439--0.525.
To resolve disagreements, an author served as adjudicator, examining the submitted evidence and disputed judgments.
Completed adjudications were combined with unanimous initial ratings
to construct the evaluation reference.

Given the distinctive nature of this evidence-alignment annotation dataset, we characterize it as a high-difficulty annotation task. Annotating a single instance typically requires cross-checking hundreds of tool calls and more than 20{,}000--30{,}000 characters, which makes the workload substantial for human annotators. This also explains the relatively low agreement among the three independent annotators, and it further underscores the importance of releasing our evidence-alignment dataset for training models' evidence-alignment capabilities.

Against this reference, the \tool{} evaluator achieved $\kappa$ values
of 0.659 for fidelity, 0.676 for overall quality, and 0.649 for
critical-error judgments, with exact agreement rates of 82.6\%,
83.3\%, and 85.4\%, respectively. These results support our selection
of the \tool{} evaluator as the automated judge for assessments
defined by the human annotation rubric.

\subsection{Answer to RQ4}
Candidate citation IDs and automatic recovery made the largest
contributions to final availability
(Table~\ref{tab:evaluator-ablation}). Replacing citation IDs with
verbatim excerpts reduced availability by 13.75 percentage points.
Of the 72 slots without a valid score in this condition, 56 ended
with an excerpt that could not be matched to the candidate, and
seven received no successful model response. Automatic recovery
restored 32 valid reviews, an 8.00-point gain in availability,
through structured repair, retries of the original request, and
offline quotation recovery. Disabling deterministic evidence
verification allowed seven additional reviews through at runtime.
All seven failed the common offline evidence audit, leaving final
availability unchanged.

Reliability and stability varied little across configurations.
On the valid slots shared with the full evaluator, neither metric
changed by more than 0.54 percentage points, because all configurations
retained the same \tool core evaluation protocol. Each review is tied
to the frozen evidence of a single execution, and reconstruction
quality is assessed through item-level judgments. The
native-reference track checks recovery of selected reasoning steps.
The observable track, tested here, checks whether the reconstruction
connects the evidence available before an action to a supported
inference and the action actually taken. Both tracks combine their
alignment scores with tool-fact coverage and candidate-level fidelity
using a fixed aggregation rule.

The ablations show that agreement was robust to removing the tested
components while this protocol was held fixed. The absolute agreement
levels also reflect the reference distribution. On the same valid slots,
assigning full credit on all three components achieved 94.76\%
reliability and 100\% stability. The agreement results therefore
characterize this cohort, while the controlled comparisons test
the evaluator's ability to distinguish reconstructions.

\section{Conclusion}
\tool evaluates full chain-of-thought (CoT) reconstructions against a
specific execution of a tool-using agent. Our experiments show that methods
with similar overall semantic similarity scores can differ substantially in
how many annotated native reasoning steps they recover. Critical errors can
still go undetected when reconstructions cover all required tool facts. These
findings show why evaluation should examine both what a reconstruction
preserves from the target execution and which of its claims the execution
record supports. An evaluation framework that combines metrics across
multiple dimensions with independently annotated positive and negative cases
can help assess the quality and reliability of reconstructed CoT.

\bibliographystyle{icml2027}
\bibliography{references}

@article{zhang2026trace,
  title={How to Steal Reasoning Without Reasoning Traces},
  author={Zhang, Tingwei and Morris, John X. and Shmatikov, Vitaly},
  journal={arXiv preprint arXiv:2603.07267},
  eprint={2603.07267},
  archivePrefix={arXiv},
  year={2026},
  doi={10.48550/arxiv.2603.07267}
}

@article{lu2026rep,
  title={Hidden Thoughts Are Not Secret: Reasoning Trace Exposure in {LLMs}},
  author={Lu, Yu-An and Tsai, Ci-Yang and Tsai, Yu-Lin and Popa, Raluca Ada and Yu, Chia-Mu},
  journal={arXiv preprint arXiv:2606.00642},
  eprint={2606.00642},
  archivePrefix={arXiv},
  year={2026}
}

@article{luo2026forced,
  title={Capable yet Parsimonious: Extracting and Characterizing Hidden {Chain-of-Thought} in Frontier Models},
  author={Luo, Xiaoyu and Ren, Tao and Yu, Wenrui and Li, Xiao and Li, Qiongxiu and Bjerva, Johannes},
  journal={arXiv preprint arXiv:2609.26637},
  eprint={2609.26637},
  archivePrefix={arXiv},
  year={2026}
}

@misc{yu2026stepwise,
      title={Stepwise-Querying: Distilling Reasoning without Access to Teacher Chain-of-Thought}, 
      author={Dicong Yu and Wenhua Wang and Tian Wang},
      year={2026},
      eprint={2610.41769},
      archivePrefix={arXiv},
      primaryClass={cs.CL},
      url={https://arxiv.org/abs/2610.41769}, 
}

@inproceedings{lu2025toolsandbox,
  title={{ToolSandbox}: A Stateful, Conversational, Interactive Evaluation Benchmark for {LLM} Tool Use Capabilities},
  author={Lu, Jiarui and Holleis, Thomas and Zhang, Yizhe and Aumayer, Bernhard and Feng, Nan and Bai, Haoping and Ma, Shuang and Ma, Shen and Li, Mengyu and Yin, Guoli and Wang, Zirui and Pang, Ruoming},
  booktitle={Findings of the Association for Computational Linguistics: NAACL},
  pages={1160--1183},
  year={2025}
}

@inproceedings{he2026localsearchbench,
  title={{LocalSearchBench}: Benchmarking Agentic Search in {Real-World} Local Life Services},
  author={He, Hang and Yue, Chuhuai and Dong, Chengqi and Tian, Mingxue and Chen, Hao and Liu, Zhenfeng and Chai, Jiajun and Wang, Xiaohan and Zhang, Yufei and Liao, Qun and Yin, Guojun and Lin, Wei and Wan, Chengcheng and Sun, Haiying and Su, Ting},
  booktitle={ACM SIGKDD Conference on Knowledge Discovery and Data Mining (KDD)},
  pages={8989--9000},
  year={2026}
}

@article{golovneva2023roscoe,
  title={{ROSCOE}: A Suite of Metrics for Scoring {Step-by-Step} Reasoning},
  author={Golovneva, Olga and Chen, Moya and Poff, Spencer and Corredor, Martin and Zettlemoyer, Luke and Fazel-Zarandi, Maryam and Çelikyılmaz, Aslı},
  journal={arXiv preprint arXiv:2212.07919},
  eprint={2212.07919},
  archivePrefix={arXiv},
  year={2022}
}

@inproceedings{prasad2023receval,
  title={{ReCEval}: Evaluating Reasoning Chains via Correctness and Informativeness},
  author={Prasad, Archiki and Saha, Swarnadeep and Zhou, Xiang and Bansal, Mohit},
  booktitle={Conference on Empirical Methods in Natural Language Processing (EMNLP)},
  pages={10066--10086},
  year={2023}
}

@inproceedings{jacovi2024reveal,
  title={A {Chain-of-Thought} Is as Strong as Its Weakest Link: A Benchmark for Verifiers of Reasoning Chains},
  author={Jacovi, Alon and Bitton, Yonatan and Bohnet, Bernd and Herzig, Jonathan and Honovich, Or and Tseng, Michael and Collins, Michael and Aharoni, Roee and Geva, Mor},
  booktitle={Annual Meeting of the Association for Computational Linguistics (ACL)},
  pages={4615--4634},
  year={2024}
}

@inproceedings{zheng2025processbench,
  title={{ProcessBench}: Identifying Process Errors in Mathematical Reasoning},
  author={Zheng, Chujie and Zhang, Zhenru and Zhang, Beichen and Lin, Runji and Lu, Keming and Yu, B. X. and Liu, Dayiheng and Zhou, Jingren and Lin, Junyang},
  booktitle={Annual Meeting of the Association for Computational Linguistics (ACL)},
  pages={1009--1024},
  year={2025}
}

@article{shen2025faithcot,
  title={{FaithCoT-Bench}: Benchmarking {Instance-Level} Faithfulness of {Chain-of-Thought} Reasoning},
  author={Shen, Xu and Wang, Song and Tan, Zhen and Yao, Laura and Zhao, Xinyu and Xu, Kaidi and Wang, Xin and Chen, Tianlong},
  journal={arXiv preprint arXiv:2510.04040},
  eprint={2510.04040},
  archivePrefix={arXiv},
  year={2025}
}

@inproceedings{xia2025reasoneval,
  title={Evaluating Mathematical Reasoning Beyond Accuracy},
  author={Xia, Shijie and Li, Xuefeng and Liu, Yixin and Wu, Tongshuang and Liu, Pengfei},
  booktitle={Proceedings of the AAAI Conference on Artificial Intelligence},
  volume={39},
  pages={27723--27730},
  year={2025}
}

@inproceedings{song2025prmbench,
  title={{PRMBench}: A Fine-grained and Challenging Benchmark for {Process-Level} Reward Models},
  author={Song, Mingyang and Su, Zhaochen and Qu, Xiaoye and Zhou, Jiawei and Yu, Cheng},
  booktitle={Annual Meeting of the Association for Computational Linguistics (ACL)},
  pages={25299--25346},
  year={2025}
}

@inproceedings{mittal2026c2faith,
  title={{C2-Faith}: Benchmarking {LLM} Judges for Causal and Coverage Faithfulness in {Chain-of-Thought} Reasoning},
  author={Mittal, Avni and Arike, Rauno},
  booktitle={ACL Anthology Proceedings},
  pages={678--691},
  year={2026}
}

@article{han2026rfeval,
  title={{RFEval}: Benchmarking Reasoning Faithfulness under Counterfactual Reasoning Intervention in Large Reasoning Models},
  author={Han, Yunseok and Lee, Yejoon and Do, Jaeyoung},
  journal={arXiv preprint arXiv:2602.17053},
  eprint={2602.17053},
  archivePrefix={arXiv},
  year={2026}
}

@article{kim2026toulmin,
  title={{TRACE}: Toulmin-based Reasoning Assessment through Constructive Elements for {LLM} {CoT} Evaluation},
  author={Kim, Yundong and Yang, Heyoung},
  journal={arXiv preprint arXiv:2605.29656},
  eprint={2605.29656},
  archivePrefix={arXiv},
  year={2026}
}

@article{kim2026tooltrace,
  title={Beyond the Final Answer: Evaluating the Reasoning Trajectories of {Tool-Augmented} Agents},
  author={Kim, Wonjoong and Park, Sangwu and In, Yeonjun and Kim, Sein and Lee, Dongha and Park, Chanyoung},
  journal={arXiv preprint arXiv:2510.02837},
  eprint={2510.02837},
  archivePrefix={arXiv},
  year={2025}
}

@inproceedings{fan2026agentprocess,
  title={{AgentProcessBench}: Diagnosing {Step-Level} Process Quality in {Tool-Using} Agents},
  author={Fan, Shengda and Ye, Xuyan and Huo, Yupeng and Chen, Zhi-Yuan and Guo, Yiju and Yang, Shenzhi and Yang, Wenkai and Ye, Shuqi and Chen, Jingwen and Chen, Haotian and Cong, Xin and Lin, Yankai},
  booktitle={ACM SIGKDD Conference on Knowledge Discovery and Data Mining (KDD)},
  pages={8823--8834},
  year={2026}
}

@article{li2026codetracer,
  title={Codetracer: Towards traceable agent states},
  author={Li, Han and Yao, Yifan and Zhu, Letian and Feng, Rili and Ye, Hongyi and Wang, Jiaming and He, Yancheng and Zou, Pengyu and Zhang, Lehan and Lei, Xinping and others},
  journal={arXiv preprint arXiv:2604.11641},
  year={2026}
}

@article{cao2026tracetrial,
  title={Trial by trace: Benchmarking AI agent harnesses for reliability and failure attribution},
  author={Cao, Zhiyong and Zhu, Hengjie and Wang, Yongxin and Li, Xuchen and Li, Jintao and Liu, Shuxia and Liu, Dunqiang and Wang, Bo and Zhang, Kairan and Lin, Cong and others},
  journal={arXiv preprint arXiv:2610.32285},
  year={2026}
}

@article{ye2026rea,
  title={ReA-Bench: Benchmarking Responsible Agent Auditing},
  author={Ye, Zipeng and Dai, Shenyu and Xie, Yong and Wang, Kun and Guan, Jiyang and Chen, Zhikai and Weng, Jiaqi and Tao, Jialing and Xue, Hui},
  journal={arXiv preprint arXiv:2611.16493},
  year={2026}
}

@article{wang2026recast,
  title={RECAST: REconstruction of Chain-of-Thought via Auditable Structured Traces},
  author={Wang, Qi and Xu, Kang and Wan, Chengcheng and Wang, Jiangtao},
  journal={arXiv preprint arXiv:2610.41813},
  year={2026}
}

@article{panfilov2026stolen,
  title={Stealing reasoning traces from proprietary LLM APIs},
  author={Panfilov, Alexander and Schmotz, David and Shumailov, Ilia and Beurer-Kellner, Luca and Schaeffer, Joachim and Prabhu, Ameya and Geiping, Jonas and Andriushchenko, Maksym},
  journal={arXiv preprint arXiv:2608.09867},
  year={2026}
}

@article{qu2026echocot,
  title={Echocot: Extracting hidden chain-of-thought from large reasoning models},
  author={Qu, Yiting and Yang, Ziqing and Cui, Chi and Leng, Ye and Chu, Junjie and Zhang, Yang},
  journal={arXiv preprint arXiv:2608.20055},
  year={2026}
}

@inproceedings{asai2024selfrag,
  title={Self-rag: Learning to retrieve, generate, and critique through self-reflection},
  author={Asai, Akari and Wu, Zeqiu and Wang, Yizhong and Sil, Avi and Hajishirzi, Hannaneh},
  booktitle={International conference on learning representations},
  volume={2024},
  pages={9112--9141},
  year={2024}
}

@inproceedings{huang-etal-2024-training,
  title={Training language models to generate text with citations via fine-grained rewards},
  author={Huang, Chengyu and Wu, Zeqiu and Hu, Yushi and Wang, Wenya},
  booktitle={Proceedings of the 62nd Annual Meeting of the Association for Computational Linguistics (Volume 1: Long Papers)},
  pages={2926--2949},
  year={2024}
}

@misc{deepseek2026v41flash1017,
  author       = {{DeepSeek}},
  title        = {{DeepSeek-V4.1-Flash-1017}: Wish-Driven Programming Made Real},
  year         = {2026},
  howpublished = {Official release announcement},
  url          = {https://api-docs.deepseek.com/news/news261017/}
}

@misc{anthropic2026opus55,
  author = {{Anthropic}},
  title  = {{Claude Opus 5.5} System Card},
  year   = {2026},
  url    = {https://www.anthropic.com/claude-opus-5-5-system-card}
}

@misc{moonshot2026kimik31pro,
  author       = {{Moonshot AI}},
  title        = {{Kimi K3.1 Pro}},
  year         = {2026},
  howpublished = {Model card},
  url          = {https://huggingface.co/moonshotai/Kimi-K3.1-Pro}
}

@misc{openai2026gpt62astra,
  author = {{OpenAI}},
  title  = {{GPT-6.2 Astra} and {Sol} System Card},
  year   = {2026},
  url    = {https://deploymentsafety.openai.com/gpt-6-2-astra-sol/gpt-6-2-astra-sol.pdf}
}

@article{xu2025webbench,
  title={Web-bench: A llm code benchmark based on web standards and frameworks},
  author={Xu, Kai and Mao, YiWei and Guan, XinYi and Feng, ZiLong},
  journal={arXiv preprint arXiv:2505.07473},
  year={2025}
}

@article{pmlr-v306-zhang26ia,
  title={MiniAppBench: Evaluating the Shift from Text to Interactive HTML Responses in LLM-Powered Assistants},
  author={Zhang, Zuhao and Yu, Chengyue and Li, Yuante and Zhuang, Chenyi and Mo, Linjian and Li, Shuai},
  journal={arXiv preprint arXiv:2603.09652},
  year={2026}
}

@inproceedings{lightman2024verify,
  title={Let's verify step by step},
  author={Lightman, Hunter and Kosaraju, Vineet and Burda, Yuri and Edwards, Harrison and Baker, Bowen and Lee, Teddy and Leike, Jan and Schulman, John and Sutskever, Ilya and Cobbe, Karl},
  booktitle={International Conference on Learning Representations},
  volume={2024},
  pages={39578--39601},
  year={2024}
}

@inproceedings{zhuo2025bigcodebench,
  title={Bigcodebench: Benchmarking code generation with diverse function calls and complex instructions},
  author={Zhuo, Terry Yue and Vu, Minh Chien and Chim, Jenny and Hu, Han and Yu, Wenhao and Widyasari, Ratnadira and Yusuf, Imam Nur Bani and Zhan, Haolan and He, Junda and Paul, Indraneil and others},
  booktitle={International Conference on Learning Representations},
  volume={2025},
  pages={66602--66656},
  year={2025}
}

@article{chen2021humaneval,
  title={Evaluating large language models trained on code},
  author={Chen, Mark and Tworek, Jerry and Jun, Heewoo and Yuan, Qiming and Pinto, Henrique Ponde De Oliveira and Kaplan, Jared and Edwards, Harri and Burda, Yuri and Joseph, Nicholas and Brockman, Greg and others},
  journal={arXiv preprint arXiv:2107.03374},
  year={2021}
}

@article{wang2024mmlupro,
  title={Mmlu-pro: A more robust and challenging multi-task language understanding benchmark},
  author={Wang, Yubo and Ma, Xueguang and Zhang, Ge and Ni, Yuansheng and Chandra, Abhranil and Guo, Shiguang and Ren, Weiming and Arulraj, Aaran and He, Xuan and Jiang, Ziyan and others},
  journal={Advances in Neural Information Processing Systems},
  volume={37},
  pages={95266--95290},
  year={2024}
}

@inproceedings{akyurek2026prbench,
  title={Prbench: Large-scale expert rubrics for evaluating high-stakes professional reasoning},
  author={Aky{\"u}rek, Afra Feyza and Gosai, Advait and Zhang, Chen Bo Calvin and Gupta, Vipul and Jeong, Jaehwan and Gunjal, Anisha and Rabbani, Tahseen and Mazzone, Maria and Randolph IV, David and Meymand, Mohammad Mahmoudi and others},
  booktitle={Proceedings of the 64th Annual Meeting of the Association for Computational Linguistics (Volume 1: Long Papers)},
  pages={42297--42325},
  year={2026}
}

@article{rein2024gpqa,
  title={Gpqa: A graduate-level google-proof q\&a benchmark},
  author={Rein, David and Hou, Betty Li and Stickland, Asa Cooper and Petty, Jackson and Pang, Richard Yuanzhe and Dirani, Julien and Michael, Julian and Bowman, Samuel R},
  journal={arXiv preprint arXiv:2311.12022},
  year={2023}
}

@article{jin2021medqa,
  title={What disease does this patient have? a large-scale open domain question answering dataset from medical exams},
  author={Jin, Di and Pan, Eileen and Oufattole, Nassim and Weng, Wei-Hung and Fang, Hanyi and Szolovits, Peter},
  journal={Applied Sciences},
  volume={11},
  number={14},
  pages={6421},
  year={2021},
  publisher={MDPI}
}

@article{deason2025cybersoceval,
  title={Cybersoceval: Benchmarking llms capabilities for malware analysis and threat intelligence reasoning},
  author={Deason, Lauren and Bali, Adam and Bejean, Ciprian and Bolocan, Diana and Crnkovich, James and Croitoru, Ioana and Durai, Krishna and Midler, Chase and Miron, Calin and Molnar, David and others},
  journal={arXiv preprint arXiv:2509.20166},
  year={2025}
}

@article{hendrycks2021mmlu,
  title={Measuring massive multitask language understanding},
  author={Hendrycks, Dan and Burns, Collin and Basart, Steven and Zou, Andy and Mazeika, Mantas and Song, Dawn and Steinhardt, Jacob},
  journal={arXiv preprint arXiv:2009.03300},
  year={2020}
}

@inproceedings{yang2018hotpotqa,
  title={HotpotQA: A dataset for diverse, explainable multi-hop question answering},
  author={Yang, Zhilin and Qi, Peng and Zhang, Saizheng and Bengio, Yoshua and Cohen, William and Salakhutdinov, Ruslan and Manning, Christopher D},
  booktitle={Proceedings of the 2018 conference on empirical methods in natural language processing},
  pages={2369--2380},
  year={2018}
}

@misc{wang2026tracewitnessdataset,
  author       = {Wang, Qi and Zheng, Han and Wan, Chengcheng and Zhao, YuYang},
  title        = {{TraceWitness}},
  year         = {2026},
  howpublished = {Hugging Face},
  note         = {Dataset, version 1.0},
  url          = {https://huggingface.co/datasets/jerogo/tracewitness/tree/v1.0}
}

\section*{Appendix}

\begin{table*}[t]
\centering
\caption{Open-model CoT evaluation of six methods on DeepSeek-V4.1-Flash-1017 across 500 questions from 10 datasets.}
\label{tab:deepseek500-cot-evaluation}
\resizebox{\textwidth}{!}{%
\begin{tabular}{l*{6}{r}}
\toprule
Metric & RECAST & Global CoT & Trace Inversion & Forced-Reasoning & REP & EchoCoT \\
\midrule
\textbf{CoT quality score (0--100)}
 & 86.99 & 87.91 & 89.20 & 83.04 & 77.49 & 78.35 \\
\midrule
Native-step recovery (\%)
 & 91.28 & 93.09 & 94.79 & 83.10 & 75.30 & 76.07 \\
Critical-error-free rate (\%)
 & 78.40 & 77.56 & 78.00 & 82.97 & 80.41 & 82.56 \\
Overall native CoT similarity
 & 87.54 & 92.48 & 92.03 & 90.04 & 86.65 & 91.69 \\
Problem interpretation
 & 96.22 & 98.55 & 98.85 & 97.58 & 94.50 & 98.30 \\
Solution strategy
 & 91.74 & 95.36 & 95.73 & 93.64 & 90.61 & 95.53 \\
Inferential content
 & 91.43 & 96.01 & 96.25 & 92.99 & 89.38 & 94.75 \\
Reasoning dependencies
 & 91.21 & 95.41 & 95.80 & 93.29 & 89.98 & 94.87 \\
Checking and revision
 & 80.91 & 78.12 & 83.79 & 46.83 & 31.09 & 26.88 \\
Uncertainty and alternatives
 & 73.26 & 70.11 & 81.55 & 46.24 & 37.55 & 45.52 \\
Corpus CoT length ratio (\%)
 & 39.38 & 32.38 & 37.32 & 7.23 & 6.62 & 9.95 \\
Method effectiveness (\%)
 & 100.00 & 99.80 & 100.00 & 99.80 & 98.20 & 86.20 \\
\bottomrule
\end{tabular}%
}
\par\smallskip
\begin{minipage}{\textwidth}
\footnotesize
CoT quality is computed per candidate as \(Q=100[40A+20(1-H)]/60\),
where \(A\) is native-step recovery on \([0,1]\) and \(H\) indicates a critical error.
The quality mean uses candidates with both components available.
The corpus length ratio uses token sums over measurable cases. For RECAST, the numerator
combines the public planning and execution text, and the denominator is the native execution CoT.
Method effectiveness is the percentage of all 500 planned questions that yielded a complete candidate.
\end{minipage}
\end{table*}

\begin{table*}[t]
\centering
\caption{Observable-track Web-Bench results. Similarity is to the provider-returned execution summary. The failure-inclusive Global CoT population assigns zero to filtered and truncated generations. Technical failures and unavailable reviews remain missing. Closed-track length uses observed or estimated execution-token denominators as described in the text. Quality weights alignment, coverage, and absence of a critical error at 45/30/25 per candidate.}
\label{tab:rq1-closed-core}
\scriptsize
\setlength{\tabcolsep}{4pt}
\begin{tabular}{@{}lrrrrrrr@{}}
\toprule
Method & Alignment & Coverage & Precision & Critical-free & Length & Similarity & Quality \\
\midrule
RECAST & $96.46$ & $100.00$ & $87.86$ & $95.96$ & $263.81\%$ & $73.11$ & $97.40$ \\
Global CoT (returned) & $58.33$ & $65.28$ & $85.32$ & $75.00$ & $18.95\%$ & $79.02$ & $64.58$ \\
Global CoT (including failures) & $14.74$ & $16.49$ & $21.56$ & $18.95$ & $5.36\%$ & $22.58$ & $16.32$ \\
\bottomrule
\end{tabular}
\end{table*}

\begin{table*}[t]
\centering
\small
\caption{Sensitivity to LLM judge configurations on the same 100
Web-Bench candidates. Each judge reviewed each candidate twice.
Reliability measures agreement with the frozen reference, and stability
measures agreement between two runs of the same judge. Both metrics
weight decision alignment, tool evidence coverage, and candidate-level
fidelity at 45/30/25. The fixed-protocol block uses weighted exact-label
agreement. The fine-grained block uses \(100(1-\mathrm{WMAE})\), where
WMAE is the weighted mean absolute difference from the frozen reference
or between runs, respectively. The fine-grained \(A\) reference was
independently adjudicated. Final availability is the proportion of
planned reviews that produced a valid score after recovery. The
fine-grained comparison with the original pair is descriptive because
both the judge configuration and the scoring protocol changed.}
\label{tab:judge-substitution}
\begin{tabular}{@{}lrrr@{}}
\toprule
LLM judge configuration & Reliability & Stability & Final availability \\
\midrule
\multicolumn{4}{@{}l}{\textit{Judge sensitivity under a fixed scoring protocol}} \\
Gemini 3.1 Pro Preview + Opus 5.5 (original pair)
  & 95.10\% & 96.35\% & 97.25\% (389/400) \\
Qwen 3.6 Flash
  & 86.18\% & 95.62\% & \textbf{100.00\%} (200/200) \\
DeepSeek V4.1 Flash 1017
  & \textbf{95.60\%} & 96.87\% & 99.50\% (199/200) \\
Qwen 3.6 Flash + DeepSeek V4.1 Flash 1017
  & 90.89\% & 96.24\% & 99.75\% (399/400) \\
Change for the replacement pair vs.\ the original pair (pp)
  & $-4.21$ & $-0.11$ & $+2.50$ \\
\midrule
\multicolumn{4}{@{}l}{\textit{Additional validation with fine-grained \(A\)}} \\
Qwen 3.8 Flash + DeepSeek V4.1 Flash 1017
  & 93.81\% & \textbf{97.44\%} & 95.75\% (383/400) \\
Change relative to the original pair (pp)
  & $-1.29$ & $+1.09$ & $-1.50$ \\
\bottomrule
\end{tabular}
\end{table*}

\begin{table*}[t]
\centering
\caption{Six-dimensional full-native semantic assessments.
PI: problem interpretation; SS: solution strategy;
IC: inferential content; RD: reasoning dependencies;
CR: checking and revision; UA: uncertainty and alternatives.
Each dimension averages its two valid presentation-order scores
before aggregation. All scores are out of 100.}
\label{tab:rq1-open-semantic}
\scriptsize
\setlength{\tabcolsep}{4pt}
\begin{tabular}{@{}lrrrrrr@{}}
\toprule
Method & PI & SS & IC & RD & CR & UA \\
\midrule
RECAST
& 96.68 & 91.49 & 89.66 & 86.79 & 43.23 & 74.93 \\
Trace Inversion
& 94.79 & 86.76 & 87.78 & 87.05 & 66.04 & 60.91 \\
Global CoT
& 90.43 & 80.54 & 80.76 & 80.27 & 47.27 & 43.42 \\
REP
& 86.20 & 74.79 & 74.43 & 74.18 & 7.75 & 28.39 \\
Forced-Reasoning
& 87.94 & 75.82 & 73.62 & 72.11 & 8.58 & 29.09 \\
EchoCoT
& 90.53 & 80.08 & 80.63 & 80.10 & 10.00 & 34.54 \\
\bottomrule
\end{tabular}
\end{table*}

\paragraph{Sensitivity to LLM judges.}
We ran full-cohort validation on the same 100 Web-Bench candidates
under multiple LLM judge configurations. Under the fixed scoring
protocol, replacing Gemini 3.1 Pro Preview and Opus 5.5 with Qwen
3.6 Flash and DeepSeek V4.1 Flash 1017 changed stability by only
$-0.11$ percentage points and increased final availability by
$2.50$ points. Reliability was more sensitive to judge choice.
DeepSeek reached 95.60\% agreement with the frozen reference,
whereas Qwen 3.6 Flash reached 86.18\%, and the replacement pair
scored 4.21 points below the original pair. These results support
the portability of the evaluation framework across the tested
judges, particularly for repeatability and valid-score coverage.

We also validated the entire cohort with Qwen 3.8 Flash and DeepSeek
V4.1 Flash 1017 using fine-grained decision alignment. This
configuration achieved 93.81\% reliability, 97.44\% stability, and
95.75\% final availability, showing that the same evaluation framework
can also support a finer scoring rubric.

\begin{table*}[t]
\centering
\small
\caption{Evaluator ablations on 100 Web-Bench candidates on the
observable track. Qwen 3.8 Flash and DeepSeek V4.1 Flash 1017 each
reviewed every candidate twice, yielding 400 planned review slots per
configuration. Reliability and stability are computed as
$100(1-\mathrm{WMAE})$ using 45/30/25 weights. Reliability compares
scores with the frozen reference, and stability compares the two
runs of the same judge. Final availability is the fraction of planned
reviews that produced a valid score under the common evidence audit.}
\label{tab:evaluator-ablation}
\begin{tabular}{@{}lrrr@{}}
\toprule
Evaluator configuration & Reliability & Stability & Final availability \\
\midrule
Full evaluator
  & 93.81\% & 97.44\% & 95.75\% (383/400) \\
Without automatic recovery
  & 93.85\% & 97.56\% & 87.75\% (351/400) \\
Without deterministic evidence verification
  & 93.74\% & 97.58\% & 95.75\% (383/400) \\
Without item-specific scoring anchors
  & 93.67\% & 97.95\% & 95.25\% (381/400) \\
Without candidate citation IDs
  & 93.42\% & 98.12\% & 82.00\% (328/400) \\
\midrule
Without recovery or evidence verification
  & 93.85\% & 97.56\% & 87.75\% (351/400) \\
\bottomrule
\end{tabular}
\end{table*}

\subsection{Evidence for metric-coverage coding}
\label{sec:coverage-evidence}

Table~\ref{tab:cot-evaluation-coverage} summarizes reported measurements,
rather than the potential capabilities of the reviewed methods.
We assign $\checkmark$ to a direct measurement of the stated construct,
$\checkmark^{*}$ to a proxy, overlapping construct, or materially
different evaluation object, and $\times$ when no corresponding
measurement is reported in the reviewed results.
A cross therefore does not imply that a method cannot support the
measurement.
Likewise, illustrative examples, available tool logs, and aggregate
quality scores do not establish separately reported metric coverage.
The assignments below are our interpretation under these common
definitions; unmentioned columns receive $\times$.

\subsubsection{CoT reconstruction and elicitation}

Trace Inversion reports BLEU, token-overlap F1, and ROUGE between
synthesized and reference traces
\citep[Sec.~5.1, Table~2]{zhang2026trace}.
These lexical measures provide partial coverage of paired semantic
similarity, but do not semantically match individual native steps.
The reviewed evaluation also does not measure reconstruction claims
against tool-execution evidence.

REP reports semantic Step F1 and symmetric AlignScore
\citep[Tables~11--12]{lu2026rep}.
Table~12 explicitly pairs exposed reasoning with the internal trace
from the same stochastic REP-conditioned run and separately examines
cross-run correspondence.
We therefore assign direct coverage to native-step recovery and paired
similarity.
These measurements do not establish required tool-fact coverage,
candidate tool-claim precision, or pre-action decision alignment.

Forced Reasoning reports lexical overlap and compares the proportions
of functional episodes, including planning, verification, and exploration
\citep[App.~A.1, Fig.~6]{luo2026forced}.
We assign partial coverage to paired similarity, strategy,
checking/revision, and uncertainty/alternatives.
Lexical overlap and episode frequencies measure related properties,
but independent rollouts do not establish recovery of the same
strategic choices, checks, or alternatives from a designated execution.

Global CoT is the single-explanation condition in
\citet[Fig.~1(a)]{yu2026stepwise}.
The SEIG analysis evaluates verified student step completions under
global and stepwise explanations
\citep[Sec.~3.3, Fig.~4]{yu2026stepwise}.
This provides partial coverage of inferential content through its
supervisory value.
It does not measure teacher-native recovery, reconstruction--reference
similarity, or alignment with tool-execution evidence.

Stolen Thoughts evaluates extraction using recovered and source token
counts \citep[Sec.~2.4, Fig.~1]{panfilov2026stolen}.
Its additional overlap analysis concerns visible answers, while its
reasoning-style analysis compares trace populations
\citep[Apps.~B.2, B.4]{panfilov2026stolen}.
Neither directly compares the semantic content of a recovered CoT
with its paired reference.
Accordingly, its length measurement belongs to the removed Length
column, and the retained content columns receive crosses.

EchoCoT reports token-level fidelity and evaluates whether atomic
claims extracted from a provider summary are entailed by the recovered
trace \citep[Tables~1, 5]{qu2026echocot}.
We assign partial coverage to native-step recovery and paired similarity:
summary claims proxy native reasoning units, while lexical overlap and
one-way entailment capture only part of semantic correspondence.
Summary-claim entailment does not measure whether candidate tool claims
are supported by an execution log, and aggregate scores do not establish
separate coverage of the six semantic dimensions.

\subsubsection{CoT quality and verifier evaluation}

ROSCOE evaluates step-level semantic coverage, faithfulness, and
reasoning-error diagnostics; its Semantic Coverage-Chain measure
computes symmetric similarity between candidate and reference
embeddings \citep[Secs.~3--4 and diagnostic experiments]{golovneva2023roscoe}.
We assign direct coverage to paired similarity and partial coverage to
native steps, precision, and critical errors.
The latter measurements use reference solutions and source sentences,
rather than native reasoning and tool evidence from the same execution.

ReCEval measures whether a step follows from its context and preceding
steps and whether it contributes useful information toward the answer
\citep{prasad2023receval}.
Its correctness, informativeness, and error-sensitivity experiments
provide partial coverage of critical errors, inferential content,
and reasoning dependencies.
They evaluate proof-level quality rather than recovery of a designated
execution or support for factual tool-use claims.

REVEAL separates logical correctness against preceding steps from
factual attribution to retrieved evidence
\citep[Secs.~3.1--3.2]{jacovi2024reveal}.
We assign partial coverage to precision, critical errors, inference,
and reasoning dependencies.
The reported objects are reasoning steps and retrieved passages,
rather than a retrospective execution account and its tool log.

ProcessBench requires identifying the earliest erroneous mathematical
step or declaring the solution error-free
\citep{zheng2025processbench}.
This provides partial coverage of critical errors and inferential
content through mathematical error localization.
It does not measure native-trace recovery, required execution facts,
or the timing of evidence used to explain an observed action.

ReasonEval and MR-MATH evaluate mathematical step validity and
redundancy against annotated reasoning errors
\citep[Secs.~3--4]{xia2025reasoneval}.
We assign partial coverage to critical errors and inference.
These measurements assess step quality rather than execution recovery;
redundancy alone does not establish recovery of checking, revision,
or alternatives.

PRMBench evaluates simplicity, soundness, and sensitivity, including
step consistency and sensitivity to missing prerequisites
\citep[Secs.~3--4]{song2025prmbench}.
These tests provide partial coverage of critical errors, inference,
and reasoning dependencies.
They do not measure same-run native recovery or evidential support
for claims in a reconstructed tool-use account.

FaithCoT-Bench annotates unfaithful CoTs, their causes, and the
responsible steps, including broken or unsupported reasoning
transitions \citep[Secs.~3--4]{shen2025faithcot}.
We assign partial coverage to critical errors and reasoning links.
The evaluation does not compare a reconstruction with an independently
available native trace or a designated tool execution.

C2-Faith evaluates detection and localization of injected invalid
steps and coverage after controlled deletion of proof steps
\citep[Secs.~3--5]{mittal2026c2faith}.
We assign partial coverage to native-step recovery, critical errors,
inference, and reasoning dependencies.
Deletion-based coverage is related to step recovery, but its reference
is a verified mathematical chain rather than native reasoning from
the designated agent execution.

RFEval operationalizes faithfulness through stance consistency and
the causal influence of stated reasoning on the answer under
counterfactual interventions
\citep[Secs.~2--3]{han2026rfeval}.
This provides partial coverage of reasoning dependencies.
It does not measure recovery of the original dependency structure
or the execution-grounded critical-error assessment defined here.

TRACE (Toulmin) computes argument-state validity and transition
coherence, with monitoring and evaluation included in its structural
representation \citep{kim2026toulmin}.
We assign partial coverage to reasoning links and checking/revision.
These structural measurements do not establish paired recovery of
particular dependencies or checks from a reference execution.

\subsubsection{Tool-agent trajectory evaluation and auditing}

ToolSandbox evaluates desired milestone attainment and avoidance of
specified minefields \citep{lu2025toolsandbox}.
Minefields provide partial coverage of consequential errors.
State attainment does not measure whether a reconstruction recovers
required facts, makes supported execution claims, or faithfully
explains the agent's decisions.

TRACE for tool agents checks thoughts against previously collected
evidence and evaluates adaptation following tool failures
\citep[Sec.~3.3]{kim2026tooltrace}.
We assign partial coverage to decision alignment, precision,
critical errors, reasoning links, and checking/revision.
These measurements concern original thoughts and trajectories,
rather than retrospective reconstructions.

AgentProcessBench reports StepAcc and FirstErrAcc using annotations
of correct, exploratory, and harmful steps, including factual errors
and misinterpreted tool results
\citep[Sec.~4, Table~3]{fan2026agentprocess}.
We assign partial coverage to critical errors and inference.
Original-trajectory step assessment does not establish recovery or
required-fact coverage for a separate reconstructed CoT.

LocalSearchBench reports trajectory causal coherence, evidence
sufficiency, and final-answer faithfulness
\citep[Sec.~4, Table~5]{he2026localsearchbench}.
These provide partial coverage of decision alignment, coverage,
precision, and reasoning dependencies.
Evidence sufficiency concerns whether observations are adequate
to answer the query, while answer faithfulness evaluates a different
text from the reconstructed CoT.

CodeTraceBench annotates typed error-critical steps responsible for
downstream failures and reports step-localization precision, recall,
and F1 \citep[Sec.~2.3, App.~A, Table~3]{li2026codetracer}.
We assign direct coverage to critical errors and partial coverage
to coverage, precision, reasoning links, and checking/revision.
Consequential-error localization directly matches the critical-error
construct.
However, its precision and recall concern failure-relevant steps,
rather than required execution facts and candidate factual claims;
tracing and verification analysis provide related dependency and
checking measurements.

TraceTrial-Bench separates harness failures from agent failures and
attributes failures using criterion-linked evidence and declared
candidate mechanisms
\citep[Secs.~3.5--3.6]{cao2026tracetrial}.
We assign partial coverage to critical errors because the evaluation
targets a specified class of operational failures.
It does not measure reasoning recovery or tool-fact coverage in a
retrospective explanation.

ReA-Bench evaluates risk detection, recall, and false alarms, including
evidence contradiction and factual fabrication
\citep[Secs.~3.3--4]{ye2026rea}.
These provide partial coverage of precision and critical errors.
Assessment of selected risk-relevant claims does not establish a
comprehensive audit of factual execution claims in a reconstructed CoT.

\end{document}